\documentclass[11pt]{article}

\usepackage[preprint]{acl}
\usepackage{times}
\usepackage{latexsym}
\usepackage[T1]{fontenc}
\usepackage[utf8]{inputenc}
\usepackage{microtype}
\usepackage{inconsolata}
\usepackage{amsmath}
\usepackage{amssymb}
\usepackage{amsthm}
\usepackage{booktabs}
\usepackage{graphicx}
\usepackage{xcolor}
\usepackage{enumitem}
\usepackage{xspace}
\usepackage{tikz}
\usetikzlibrary{arrows.meta,calc,positioning}
\usepackage{algorithm}
\usepackage{algpseudocode}

\newtheorem{proposition}{Proposition}
\newtheorem{assumption}{Assumption}
\newcommand{\method}{\textup{\textsc{Folio}}\xspace}
\newcommand{\K}{K}

\title{Folio: Retractable Nogoods and Shared Lemmas for Multi-Branch LLM Reasoning}

\author{
Jiahao Luo,
Wenhao Xie,
Shan Wang,
Ruichen Pan,
Tianyu Cheng\\
Capital University of Economics and Business
}

\begin{document}
\maketitle

\begin{abstract}
Multi-branch test-time search can turn a verified contradiction into a
\emph{nogood}, a set of claims that cannot hold together, and prune every
branch that repeats it.  Such pruning is permanent even when a fallible verifier
produced the nogood, it learns only from failures, and matching every nogood
against every branch by entailment costs a call per pair.  We present \method, a
shared record of the search.  Nogoods certified only by a language-model
verifier are defeasible: the branches they prune are frozen, a random fraction is
audited, and an audit that reaches an accepted answer retracts the nogood and
restores its branches.  Supported claims become lemmas reused by any branch with
the same premises, and each nogood watches two of its claims per branch, so
entailment is checked only when a watched claim appears.  We bound the expected
damage of an unsound nogood by the inverse of the audit rate times audit
sensitivity.  With Qwen2.5-7B on MATH, ProofWriter, Blocksworld, and HumanEval,
\method reaches 79.5\% macro accuracy, 0.9 points above permanent nogoods with 9\%
fewer tokens, and cuts the problems whose last correct path is pruned from 2.8
to 0.9 points; a portfolio of generators sharing one folio reaches 80.4\%.
\end{abstract}

\section{Introduction}
\label{sec:intro}

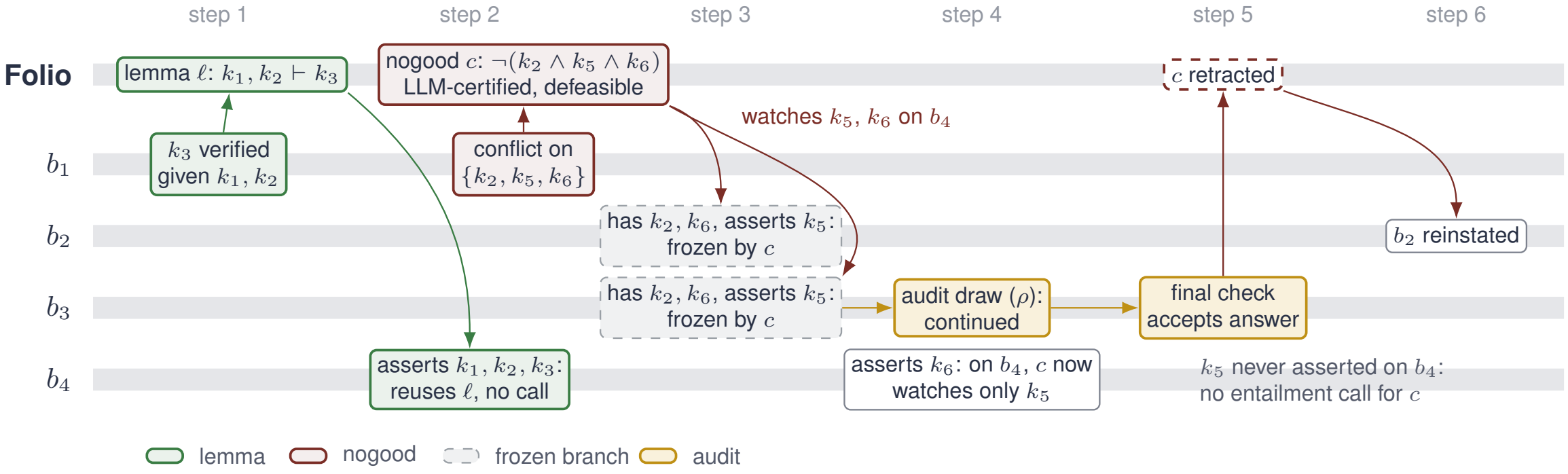
\begin{figure*}[t]
\centering
\resizebox{\textwidth}{!}{
\definecolor{fInk}{HTML}{283044}
\definecolor{fBook}{HTML}{7B2D26}
\definecolor{fLem}{HTML}{3A7D44}
\definecolor{fAud}{HTML}{D4A017}
\definecolor{fGray}{HTML}{9AA0A6}
\def\fsm{\fontsize{7}{8.4}\selectfont}
\begin{tikzpicture}[
  >=Latex, font=\sffamily,
  lane/.style={anchor=east, text=fInk, font=\sffamily\small\bfseries},
  note/.style={text=fInk!80, font=\sffamily\fsm, align=left},
  ev/.style={draw=fInk!60, fill=white, rounded corners=2pt, line width=0.5pt,
    font=\sffamily\fsm, text=fInk, inner sep=2.2pt, align=center},
  cl/.style={ev, draw=fBook, fill=fBook!8, line width=0.8pt},
  lm/.style={ev, draw=fLem, fill=fLem!10, line width=0.8pt},
  au/.style={ev, draw=fAud!90!black, fill=fAud!15, line width=0.8pt},
  fr/.style={ev, draw=fGray, fill=fGray!15, dashed},
  arr/.style={->, fInk!55, line width=0.5pt},
]
\def\Y#1{#1}
\foreach \y/\n in {4.2/Folio, 3.2/$b_1$, 2.4/$b_2$, 1.6/$b_3$, 0.8/$b_4$} {
  \draw[fInk!12, line width=7pt] (0.2,\y) -- (16.6,\y);
  \node[lane] at (0.1,\y) {\n};
}
\foreach \x/\t in {1.6/1,4.4/2,7.2/3,10.0/4,12.8/5,15.4/6}
  \node[note, text=fInk!50] at (\x,4.85) {step \t};
\node[lm] (l1) at (1.6,3.2) {$k_3$ verified\\given $k_1,k_2$};
\node[cl] (cf) at (5.0,3.2) {conflict on\\$\{k_2,k_5,k_6\}$};
\node[lm] (L) at (1.75,4.2) {lemma $\ell$: $k_1,k_2\vdash k_3$};
\node[cl, minimum width=2.2cm] (C) at (5.0,4.2) {nogood $c$: $\neg(k_2\wedge k_5\wedge k_6)$\\LLM-certified, defeasible};
\draw[arr, fLem] (l1) -- (L);
\draw[arr, fBook] (cf) -- (C);
\node[note, text=fBook, anchor=west] at (7.3,3.72) {watches $k_5$, $k_6$ on $b_4$};
\node[fr] (p2) at (7.2,2.4) {has $k_2,k_6$, asserts $k_5$:\\frozen by $c$};
\node[fr] (p3) at (7.2,1.6) {has $k_2,k_6$, asserts $k_5$:\\frozen by $c$};
\draw[arr, fBook] (C.south east) to[out=-20,in=90] (p2.north);
\draw[arr, fBook] (C.south east) to[out=-30,in=60] (p3.north east);
\node[au] (a3) at (10.0,1.6) {audit draw ($\rho$):\\continued};
\draw[arr, fAud!90!black] (p3) -- (a3);
\node[au] (acc) at (12.8,1.6) {final check\\accepts answer};
\draw[arr, fAud!90!black] (a3) -- (acc);
\node[cl, fill=white, draw=fBook, dashed] (R) at (12.8,4.2) {$c$ retracted};
\draw[arr, fBook] (acc.north) to[out=90,in=-90] (R.south);
\node[ev] (r2) at (15.4,2.4) {$b_2$ reinstated};
\draw[arr, fBook] (R.south east) to[out=-20,in=90] (r2.north);
\node[lm] (u4) at (4.4,0.8) {asserts $k_1,k_2,k_3$:\\reuses $\ell$, no call};
\draw[arr, fLem] (L.south east) to[out=-40,in=90] (u4.north);
\node[ev] (w4) at (10.0,0.8) {asserts $k_6$: on $b_4$, $c$ now\\watches only $k_5$};
\node[note] at (13.9,0.8) {$k_5$ never asserted on $b_4$:\\no entailment call for $c$};
\node[lm, minimum width=0.4cm] at (1.0,-0.05) {}; \node[note, anchor=west] at (1.25,-0.05) {lemma};
\node[cl, minimum width=0.4cm] at (2.6,-0.05) {}; \node[note, anchor=west] at (2.85,-0.05) {nogood};
\node[fr, minimum width=0.4cm] at (4.3,-0.05) {}; \node[note, anchor=west] at (4.55,-0.05) {frozen branch};
\node[au, minimum width=0.4cm] at (6.5,-0.05) {}; \node[note, anchor=west] at (6.75,-0.05) {audit};
\end{tikzpicture}}
\caption{\method on a toy run with four branches.  At step~1, branch $b_1$
verifies claim $k_3$ from $k_1$ and $k_2$, which becomes the lemma $\ell$; branch
$b_4$ later asserts the same premises and conclusion and reuses $\ell$ without a
verifier call.  At step~2, a conflict on $b_1$ yields the nogood $c$ over
$\{k_2,k_5,k_6\}$, certified only by the language-model verifier and hence
defeasible.  At step~3, branches $b_2$ and $b_3$ complete it and are frozen, not
deleted; $b_3$ is drawn for an audit and continued.  At step~5, the audit reaches
an answer that the final check accepts, so $c$ is retracted and $b_2$ is
reinstated.  On $b_4$, which asserts $k_2$ and $k_6$, $c$ watches only $k_5$; since
$b_4$ never asserts $k_5$, no entailment call is ever made for $c$ on $b_4$.}
\label{fig:overview}
\end{figure*}

Test-time search lets a language model explore several branches of a solution
and a verifier reject the faulty ones \citep{yao2023tot,hao2023rap,zhou2024lats}.
Conflict-driven variants go further, as conflict-driven clause learning does in
SAT solvers \citep{marques1999grasp,moskewicz2001chaff}: a rejected branch yields a
set of claims that cannot hold together, the set is kept as a \emph{nogood}, and
every branch that would repeat it is pruned without another check.  When
mistakes recur across branches, as when several samples make the same
unfounded assumption, this saves a verifier call per recurrence.

Three properties of this design limit what it saves and what it risks.  First,
pruning is permanent although the verifier is fallible.  A nogood certified by
an executable witness is a fact about the problem; one certified only by a
language-model judge is a hypothesis, and when it is wrong, every branch it prunes
may have been the correct one, with no way back.  Second, it learns only from
failures.  Claims that pass verification in one branch are verified again in the
next, although the same premises support the same conclusion.  Third, deciding
whether a branch repeats a nogood is itself expensive when claims are matched by
entailment rather than string identity, and a search that matches every nogood
against every branch at every step pays for many matches that cannot succeed.

\method keeps a shared record, a folio, of what the search has established, and
treats it the way truth maintenance systems treat beliefs
\citep{doyle1979tms,dekleer1986atms}: every entry carries its justification, and
entries resting on weak evidence can be withdrawn (Figure~\ref{fig:overview}).
Nogoods certified only by a language-model verifier are \emph{defeasible}: the
branches they prune are frozen, a random fraction is audited, and an audit that
reaches an accepted answer retracts the nogood and restores its branches.
Supported claims become \emph{lemmas} keyed by their premises and are reused by
every branch that shares them.  And each nogood \emph{watches} two of its claims per
branch, as two-watched-literal propagation does in Chaff
\citep{moskewicz2001chaff}, so entailment is checked only when a watched claim
appears.

With Qwen2.5-7B-Instruct as generator on MATH-500, ProofWriter, Blocksworld,
and HumanEval, \method reaches 79.5\% macro accuracy, 0.9 points above permanent
nogoods and 2.0 above verifier-guided best-first search, with 9\% and 25\% fewer
tokens.  On frozen candidate lattices, permanent pruning removes the last correct
path within the budget on 2.8 points of problems and \method on 0.9.  A portfolio
of generators sharing one folio reaches 80.4\%.

Our contributions are:
\begin{itemize}[leftmargin=*,nosep]
  \item \textbf{Retractable nogoods.}  Defeasible nogoods freeze rather than
  delete, audits retract unsound ones and restore their branches, and the
  expected number of valid branches an unsound nogood prunes before retraction
  is less than $1/(\rho s)$ for audit rate $\rho$ and audit sensitivity $s$.
  \item \textbf{Shared lemmas.}  Verified claims are memoized by premises and
  conclusion, so verification is paid once per distinct inference rather than
  once per branch, with identical verdicts under a local, deterministic verifier.
  \item \textbf{Watched-claim propagation.}  Two watches per nogood and branch
  detect every violation that eager matching detects, under a retrieval-recall
  condition, call the entailment model only on watch events, and need no update
  on backjumping.
  \item \textbf{Portfolio search.}  Certified nogoods and lemmas are shared
  safely among generators of different models searching the same problem, and
  defeasible ones only after probation.
\end{itemize}

\section{Preliminaries}
\label{sec:prelim}

\paragraph{Branches and claims.}
For a problem $x$, a generator samples branches, and an extractor turns each
branch $b$ into decision-critical claims with support edges.  Claims are
canonicalized into global identifiers, so paraphrases that pass a bidirectional
entailment test share an identifier, and $\K(b)$ is the set of claim
identifiers that $b$ asserts.  A branch \emph{entails} a claim $q$ if
$q\in\K(b)$ or an entailment model judges that the claims of $b$ entail $q$.

\paragraph{Nogoods.}
When a verifier refutes a claim, a conflict extractor returns a set $S$ of
claims that cannot hold together, with a witness, and deletion minimization
shrinks $S$.  The resulting nogood $c=(S_c,\mathit{tier}_c)$ is
\emph{certified} if its witness was checked by an external procedure, such as
code execution, exact arithmetic, or a rule engine, and \emph{defeasible} if only a
language-model verifier vouches for it.  A branch \emph{violates} $c$ if it
entails every claim of $S_c$.  A nogood is \emph{sound} if no branch that leads to
a correct answer violates it.

\paragraph{Final check and budget.}
A complete branch is accepted by a final check, independent of the search-time
verifier, and the search returns the first accepted answer.  Every generated and
verifier token counts toward a per-problem budget.

\section{\method}
\label{sec:method}

\subsection{Retractable Nogoods}
\label{sec:retract}

Every entry in the folio records its justification: the witness, which checks
confirmed it, and the branch it came from.  A branch that violates a certified
nogood is deleted.  A branch that violates a defeasible nogood is
\emph{frozen}: it leaves the set of live branches, but its claims, graph, and
frontier are kept, and the folio records which nogood froze it.

\paragraph{Audits.}
With probability $\rho$, independently for each pruning by a defeasible nogood,
the branch is kept alive as an \emph{audit branch} at low priority and with a
capped continuation budget.  If an audit branch reaches an answer that the final
check accepts, the nogood it violated is unsound, since a branch that violates it
leads to an accepted answer.  \method then \emph{retracts} the nogood: it removes
it from the folio and reinstates every branch it froze that no other active
nogood still freezes.  An audit that ends in a rejected or unfinished branch
leaves the nogood in place.

\paragraph{Why freezing suffices.}
Freezing costs memory, not tokens: a frozen branch is not extended or verified
until it is reinstated.  Retraction restores the exact state the search had
built, so the only lasting cost of an unsound defeasible nogood is the budget
spent before its retraction, and Proposition~\ref{prop:audit} bounds how many
valid branches it can freeze in the meantime.

\subsection{Shared Lemmas}
\label{sec:lemmas}

When a claim $o$ passes verification in some branch, given the claims $P$ that
support it, \method records the lemma $P\vdash o$ with the tier of the check that
passed it.  A later branch that asserts $o$ and entails every claim of $P$ marks
$o$ supported without a verifier call.  Lemmas are keyed by the identifiers of
$P$ and $o$, so lookup is a set test; premises matched by entailment rather than
identity use the same watched mechanism as nogoods, with the lemma's premises as
the watched claims.  A lemma inherits the tier of its check, so a lemma passed by
the language-model verifier is reused only where that verifier's verdict would
have been accepted.

\subsection{Watched-Claim Propagation}
\label{sec:watch}

For every live branch $b$ and nogood $c$ with $|S_c|\ge2$, \method keeps two
\emph{watched} claims of $S_c$ that $b$ does not yet entail.  When $b$ gains a claim,
\method retrieves the nogood claims that it may entail, by identifier and by
embedding similarity above a threshold, and only for nogoods that watch a
retrieved claim on $b$ does it act.  If the watched claim is confirmed entailed,
the watch moves to another claim of $S_c$ that $b$ does not entail.  If no such claim
exists, $c$ is \emph{unit} on $b$: one claim remains, and $b$ violates $c$ as soon
as it entails that claim, which is then checked with $c$'s other claims.  When a
backjump removes claims from $b$, watched claims stay unentailed, so the watches
remain valid and nothing is updated, exactly as in Chaff
\citep{moskewicz2001chaff}.

\begin{algorithm}[t]
\caption{One step of \method}
\label{alg:folio}
\small
\begin{algorithmic}[1]
\State pick a live branch $b$ and an open obligation $o$
\If{a lemma $P\vdash o$ matches $b$} mark $o$ supported; \textbf{return} \EndIf
\State verify $o$; on pass, add lemma $P\vdash o$ with its tier
\If{$o$ is refuted}
  \State minimize the conflict to $S$; add nogood $c$ with its tier
  \State set two watches of $c$ on every live branch; backjump $b$
\EndIf
\For{each claim newly asserted on a live branch $b'$}
  \For{nogoods $c$ watching a retrieved match on $b'$}
    \State move the watch, or, if $c$ is unit and violated:
    \State \quad delete $b'$ if $c$ is certified; else freeze $b'$,
    \State \quad and with probability $\rho$ keep $b'$ as an audit branch
  \EndFor
\EndFor
\If{an audit branch is accepted} retract its nogood; reinstate \EndIf
\end{algorithmic}
\end{algorithm}

\subsection{Portfolio Search}
\label{sec:portfolio}

Generators of different families make different mistakes, so running several
in parallel on one problem diversifies the branches, as portfolio SAT solvers
diversify their search \citep{hamadi2009manysat}.  \method shares one folio among
them.  Certified nogoods and lemmas are shared at once, since they are facts about
the problem rather than about the generator that found them.  Defeasible nogoods
are shared only after a probation, a number of audits without retraction, and
only if they have few claims, which echoes the quality filters that parallel
solvers apply to the clauses they exchange \citep{audemard2009glucose}.

\section{Analysis}
\label{sec:analysis}

\paragraph{Damage of an unsound nogood.}
Audits bound how much an unsound defeasible nogood can freeze before it is
withdrawn.

\begin{proposition}[Audits]
\label{prop:audit}
Let $c$ be an unsound defeasible nogood, call a pruning by $c$ \emph{harmful} if
the pruned branch can still reach an accepted answer, and suppose an audit of a
harmful pruning reaches an accepted answer within its cap with probability at
least $s$.  If audits are drawn independently with probability $\rho$, the expected
number of harmful prunings by $c$ before its retraction is at most
$(1-\rho s)/(\rho s)<1/(\rho s)$, and after retraction every branch that $c$ froze is
reinstated unless another active nogood freezes it.
\end{proposition}

\noindent\textit{Proof.}
Each harmful pruning independently triggers a retraction with probability at
least $\rho s$, so the number of harmful prunings before the first retraction is
dominated by a geometric random variable with success probability $\rho s$, whose
mean is $(1-\rho s)/(\rho s)$.  Prunings that are not harmful remove no reachable
accepted answer and do not count.  Retraction reinstates the branches recorded as
frozen by $c$, except those that another nogood also freezes, which remain
frozen by that nogood alone.\hfill$\square$

\noindent
The bound is per nogood and independent of how many branches the nogood
matches, and it trades against cost: each pruning spends, in expectation, $\rho$
times the capped audit budget.  A certified nogood is never audited, and if its
witness check is sound, it is never harmful.

\paragraph{Lemmas.}
Memoization changes cost, not verdicts, under the assumption that a verdict
depends only on what it checks.

\begin{assumption}[Local, deterministic checks]
\label{ass:local}
The verdict of a check of claim $o$ depends only on $o$ and its premises $P$, and
repeated checks of the same $(P,o)$ return the same verdict.
\end{assumption}

\begin{proposition}[Lemmas]
\label{prop:lemma}
Under Assumption~\ref{ass:local}, a search that reuses lemmas reaches the same
verdict on every obligation as one that re-verifies it, and it calls the
verifier once per distinct pair $(P,o)$ rather than once per branch that asserts
it.
\end{proposition}

\noindent\textit{Proof.}
A lemma is reused only for an obligation with the same conclusion and premises,
whose re-verification would, by the assumption, return the verdict that the
lemma records.  The first check of each distinct pair is the only one that calls
the verifier.\hfill$\square$

\noindent
When verdicts are stochastic, reuse makes the verifier's errors on one inference
recur in every branch that uses it, where re-verification would sometimes catch
them.  Lemmas from external checks are unaffected, and lemmas from the
language-model verifier keep that verifier's tier.

\paragraph{Watched claims.}
Lazy propagation loses nothing that eager propagation finds.

\begin{proposition}[Watches]
\label{prop:watch}
Suppose that whenever a branch comes to entail a nogood claim $q$, the claim it
asserts retrieves $q$ (retrieval recall).  Then for every branch and nogood, \method
detects a violation whenever matching every claim of the nogood against the
branch would, calls the entailment model only for nogoods that watch a retrieved
claim, and needs no change to its watches when a backjump removes claims.
\end{proposition}

\noindent\textit{Proof sketch.}
The invariant is that a nogood with two watched claims that a branch does not
entail is not violated on that branch.  It holds when watches are set, since
they are chosen among unentailed claims, or the nogood is unit.  A branch can
come to entail a watched claim only by asserting a claim, which retrieves it by
assumption, so \method sees every event that could break the invariant and either
restores it by moving the watch or finds the nogood unit, in which case the last
claim is checked as soon as it is retrieved.  Entailment is called only on these
events.  Removing claims cannot make an unentailed claim entailed, so a backjump
preserves the invariant.  Appendix~\ref{app:proofs} gives the details.
\hfill$\square$

\paragraph{Portfolio.}
Sharing is safe for what is certified.

\begin{proposition}[Sharing]
\label{prop:share}
A certified nogood or lemma is valid for every generator searching the same
problem, so sharing it never prunes a valid branch or accepts an unsupported
claim that the original worker would not.  A defeasible nogood shared with $W$
workers can make at most $W$ times as many harmful prunings as in one worker, each
retracted by the bound of Proposition~\ref{prop:audit} with audits pooled across
workers.
\end{proposition}

\noindent\textit{Proof.}
A certified nogood or lemma is a statement about the problem's claims checked by
an external procedure, which does not depend on the generator.  For a defeasible
nogood, each worker's harmful prunings are audited at rate $\rho$, and a retraction
in any worker removes it from the shared folio, so the pooled count of harmful
prunings before retraction obeys the same geometric bound.\hfill$\square$

\noindent
Appendix~\ref{app:example} walks through Figure~\ref{fig:overview} with these
rules.

\section{Experiments}
\label{sec:experiments}

\begin{table*}[t]
\centering
\small
\setlength{\tabcolsep}{6pt}
\begin{tabular}{@{}lcccccc@{}}
\toprule
Method & MATH & ProofWriter & Blocksworld & HumanEval & Macro & 7B-eq.\ tokens \\
\midrule
Direct generation & 62.8 & 85.0 & 78.4 & 61.6 & 72.0 & 4.1K \\
Verifier-guided best-first & 68.4 & 91.2 & 84.0 & 66.5 & 77.5 & 16.8K \\
Permanent nogoods & 70.0 & 92.0 & 85.2 & 67.1 & 78.6 & 13.9K \\
Retractable nogoods only & 70.8 & 92.4 & 85.8 & 68.0 & 79.3 & 14.7K \\
\method & 71.0 & 92.6 & 86.0 & 68.3 & 79.5 & 12.6K \\
\midrule
\method, heterogeneous portfolio & \textbf{72.0} & \textbf{93.2} & \textbf{87.0} & \textbf{69.5} & \textbf{80.4} & 14.1K \\
\bottomrule
\end{tabular}
\caption{Accuracy (\%; pass@1 on HumanEval) under a budget of 32K
7B-equivalent tokens per problem, averaged over three seeds, with 7B-equivalent
tokens per problem.  The single-generator rows use Qwen2.5-7B-Instruct as
generator; the portfolio row shares one folio among Qwen2.5-7B, Llama-3.1-8B, and
Gemma-2-9B generators.}
\label{tab:main}
\end{table*}

\subsection{Setup}
\label{sec:setup}

Qwen2.5-7B-Instruct \citep{yang2024qwen25} generates branches and
Qwen2.5-14B-Instruct verifies claims.  We evaluate on MATH-500
\citep{hendrycks2021math}, 500 ProofWriter problems \citep{tafjord2021proofwriter},
500 PlanBench Blocksworld instances \citep{valmeekam2023planbench}, and the 164
HumanEval problems \citep{chen2021codex}, with three seeds.  Cost is measured in
7B-equivalent tokens, $T_{\mathrm{eq}}=\sum_mT_m\,N_m/7\mathrm B$, where $T_m$ counts
the input and output tokens of model $m$ and $N_m$ its parameters, so every token of
the 14B verifier counts twice; each problem has a budget of 32K 7B-equivalent
tokens.  Audits use $\rho=0.10$, and an audit branch may spend at most 2,048
7B-equivalent tokens, including continued generation and verifier calls, all
charged to the problem's budget.  \emph{Verifier-guided best-first} search scores partial branches
with the verifier and learns nothing from conflicts.  \emph{Permanent nogoods}
learns semantic nogoods and deletes every branch that violates one.  Both
nogood baselines match nogoods to branches by retrieval followed by entailment,
for every retrieved pair at every step.  \emph{Retractable nogoods only} adds freezing, audits, and
retraction, without lemmas or watched propagation, and \method adds both.  The
portfolio runs Qwen2.5-7B-Instruct, Llama-3.1-8B-Instruct, and Gemma-2-9B-it,
each with four initial branches, sharing the 14B verifier, one folio, and the
32K budget, with their tokens weighted by $8/7$ and $9/7$ for the larger
generators.  For the
safety analysis, all methods also traverse frozen candidate lattices, on which
\emph{budget reachability} is the share of problems whose lattice holds a correct
answer reachable within 32K tokens, \emph{post-pruning reachability} also
requires the path to avoid every branch the method finally pruned, the
\emph{last-correct-path loss} is their difference, and the \emph{search gap} is
post-pruning reachability minus accuracy.

\subsection{Main Results}
\label{sec:main}

\method reaches 79.5\% macro accuracy with 12.6K 7B-equivalent tokens per problem
(Table~\ref{tab:main}), 0.9 points above permanent nogoods with 9\% fewer tokens,
and 2.0 points above verifier-guided best-first search with 25\% fewer tokens.  It
improves on permanent nogoods on every task, by 0.4 to 1.2 points.  The two halves
of \method contribute differently.  Making nogoods retractable accounts for most
of the accuracy gain, 0.7 of the 0.9 points, but it costs 0.8K more tokens than
permanent nogoods, which is the price of audits.  Lemmas and watched propagation
then add 0.2 points and remove 2.1K tokens, bringing \method below the cost of
permanent nogoods, consistent with verification being reused across branches and
entailment checks being skipped where no watched claim appears.

\subsection{Retraction and Audits}
\label{sec:audit-results}

\begin{table}[t]
\centering
\small
\begin{tabular}{@{}lcc@{}}
\toprule
Frozen-lattice metric & Permanent & \method \\
\midrule
Oracle reachability & 84.7 & 84.7 \\
Budget reachability (32K) & 82.0 & 82.0 \\
Post-pruning reachability & 79.2 & \textbf{81.1} \\
Last-correct-path loss & 2.8 & \textbf{0.9} \\
Accuracy & 78.6 & \textbf{79.5} \\
Search gap & \textbf{0.6} & 1.6 \\
\bottomrule
\end{tabular}
\caption{Frozen-lattice diagnostics (\%; losses and gaps in points) for
permanent nogoods and \method.}
\label{tab:lattice}
\end{table}

\begin{figure}[t]
\centering
\includegraphics[width=\columnwidth]{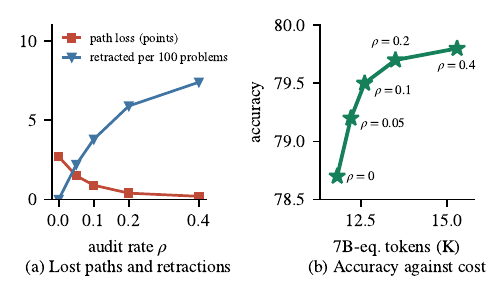}
\caption{Sweeping the audit rate $\rho$: (a)~last-correct-path loss and nogoods
retracted per 100 problems; (b)~accuracy against 7B-equivalent tokens.}
\label{fig:rho}
\end{figure}

Retraction recovers most of the correct paths that permanent pruning destroys
(Table~\ref{tab:lattice}).  With permanent nogoods, the last correct path within
the budget is pruned on 2.8 points of problems; with \method the loss is 0.9
points, and post-pruning reachability rises from 79.2\% to 81.1\%.  The search gap
moves the other way, from 0.6 to 1.6 points: by keeping more branches alive,
\method leaves more correct paths for the search to find, and it finds most but not
all of them within the budget.

Retractions are rare and targeted.  Per 100 problems, \method learns 1,856
nogoods, 713 certified and 1,143 defeasible, and freezes branches 972 times.  It
launches 98 audits, as $\rho=0.10$ predicts; 72 reach a final answer, 4.1 are
accepted, and they retract 3.8 distinct nogoods and reinstate 18.6 frozen
branches.  The measured audit sensitivity is $s=0.62$, and an unsound nogood
makes 4.3 harmful freezes on average before its retraction, below the bound of
Proposition~\ref{prop:audit}, $(1-\rho s)/(\rho s)=15.1$ at this $\rho$ and $s$.

The audit rate trades lost paths for tokens (Figure~\ref{fig:rho}).  Without
audits, frozen branches are never reinstated, accuracy is 78.7\%, and the path
loss is 2.7 points.  At $\rho=0.05$, 0.10, 0.20, and 0.40, the path loss falls to 1.5,
0.9, 0.4, and 0.2 points and retractions rise to 2.2, 3.8, 5.9, and 7.4 per 100
problems, while tokens grow from 11.8K to 12.2K, 12.6K, 13.5K, and 15.3K.  Accuracy
gains flatten above $\rho=0.10$, 0.3 points more at $\rho=0.40$ for 2.7K more tokens,
so we use $\rho=0.10$.

\subsection{Shared Lemmas}
\label{sec:lemma-results}

\begin{table}[t]
\centering
\small
\setlength{\tabcolsep}{3pt}
\begin{tabular}{@{}lccccc@{}}
\toprule
Lemmas & Verified & Reused & Rate & Tokens & Acc. \\
\midrule
None & 27.6 & 0.0 & 0\% & 13.7K & 79.5 \\
Certified only & 24.1 & 3.5 & 12.7\% & 13.2K & 79.5 \\
All, tier-matched & 20.8 & 6.8 & 24.6\% & \textbf{12.6K} & 79.5 \\
\bottomrule
\end{tabular}
\caption{Lemma reuse per problem: obligations verified, obligations resolved
by a lemma, share of obligations resolved by reuse, 7B-equivalent tokens, and
accuracy (\%).}
\label{tab:lemmas}
\end{table}

Lemmas save verification without changing accuracy (Table~\ref{tab:lemmas}), as
Proposition~\ref{prop:lemma} predicts.  Without reuse, a problem verifies 27.6
obligations.  Reusing only certified lemmas resolves 3.5 of them without a call,
12.7\%, and reusing every lemma at its own tier resolves 6.8, 24.6\%, which lowers the
cost from 13.7K to 12.6K tokens while accuracy stays at 79.5\%.  A problem stores
18.2 distinct lemmas, and 4.9 of them are reused at least once.

\subsection{Watched-Claim Propagation}
\label{sec:watch-results}

\begin{table}[t]
\centering
\small
\setlength{\tabcolsep}{3pt}
\begin{tabular}{@{}lcccc@{}}
\toprule
Matching & Pairs & Calls & Recall & Tokens \\
\midrule
Eager, all pairs & 1{,}284 & 72.4 & \textbf{100\%} & 15.8K \\
Retrieval-gated eager & 186 & 31.5 & 99.4\% & 13.9K \\
Two watched claims & \textbf{43} & \textbf{9.6} & 99.1\% & \textbf{12.6K} \\
\bottomrule
\end{tabular}
\caption{Nogood propagation per problem: nogood--branch pairs considered,
entailment calls, recall of the violations that exhaustive matching finds, and
7B-equivalent tokens.}
\label{tab:watch}
\end{table}

Watching two claims per nogood and branch cuts propagation work by an order of
magnitude (Table~\ref{tab:watch}).  Matching every nogood against every branch
considers 1,284 pairs and makes 72.4 entailment calls per problem; gating the
same matching by retrieval reduces this to 186 pairs and 31.5 calls; and watched
claims to 43 pairs and 9.6 calls, 87\% fewer calls than all-pairs matching.
Watched propagation finds 99.1\% of the violations that exhaustive matching
finds.  The 0.9\% it misses are retrieval misses of the embedding index, which
Proposition~\ref{prop:watch} excludes by assumption, rather than failures of the
watch invariant.

\subsection{Portfolio Search}
\label{sec:portfolio-results}

\begin{table}[t]
\centering
\small
\begin{tabular}{@{}lcc@{}}
\toprule
Setting & Accuracy & Tokens \\
\midrule
One generator, \method & 79.5 & \textbf{12.6K} \\
Three generators, separate folios & 80.0 & 17.8K \\
Three, certified entries shared & 80.3 & 15.2K \\
Three, full sharing & \textbf{80.4} & 14.1K \\
\bottomrule
\end{tabular}
\caption{Portfolio search: macro accuracy (\%) and 7B-equivalent tokens per
problem.}
\label{tab:portfolio}
\end{table}

Sharing one folio among the three generators raises macro accuracy to 80.4\%, 0.9
points above single-generator \method, with gains on every task, from 0.6 points
on ProofWriter to 1.2 on HumanEval (Table~\ref{tab:main}).  Most of the accuracy
gain comes from the diversity of the generators: with a separate folio each, the
three reach 80.0\% (Table~\ref{tab:portfolio}).  Sharing mainly saves compute.
Sharing certified entries alone lowers the cost from 17.8K to 15.2K tokens and adds
0.3 points, and full sharing, with defeasible nogoods after probation, lowers it to
14.1K and adds 0.1 more, so sharing contributes 0.4 points and 3.7K tokens in
total.  The full portfolio still uses 16\% fewer tokens than verifier-guided
best-first search with one generator.

\subsection{Ablations}
\label{sec:ablation}

\begin{table}[t]
\centering
\small
\setlength{\tabcolsep}{3pt}
\begin{tabular}{@{}lcccc@{}}
\toprule
Variant & Acc. & Tokens & Post. & Loss \\
\midrule
\method & \textbf{79.5} & 12.6K & 81.1 & 0.9 \\
No audits, permanent freeze & 78.7 & \textbf{11.8K} & 79.3 & 2.7 \\
Delete defeasible prunes & 78.6 & 11.9K & 79.2 & 2.8 \\
$-$ shared lemmas & \textbf{79.5} & 13.7K & 81.1 & 0.9 \\
$-$ watched propagation & \textbf{79.5} & 13.9K & 81.1 & 0.9 \\
$-$ conflict minimization & 79.3 & 13.5K & \textbf{81.4} & \textbf{0.6} \\
All nogoods defeasible & \textbf{79.5} & 13.8K & 81.2 & 0.8 \\
\bottomrule
\end{tabular}
\caption{Ablations: accuracy (\%), 7B-equivalent tokens, post-pruning
reachability (\%), and last-correct-path loss (points).}
\label{tab:ablation}
\end{table}

Table~\ref{tab:ablation} separates the mechanisms by what they buy.  Retraction
buys accuracy: freezing without audits or deleting defeasibly pruned branches
loses 0.8 and 0.9 points and raises the path loss to 2.7 and 2.8 points, although
both are cheaper.  Lemmas and watched propagation buy tokens: removing them keeps
accuracy and reachability unchanged but raises the cost to 13.7K and 13.9K, the
latter with retrieval-gated matching in place of watches.
Without conflict minimization, nogoods are larger and match fewer branches, which
loses fewer paths, 0.6 points, but costs 0.9K more tokens and 0.2 points of
accuracy.  Treating certified nogoods as defeasible too changes accuracy by
nothing and costs 1.2K tokens of unneeded audits, which supports auditing only what
a language-model judge certified.

\section{Related Work}
\label{sec:related}

\paragraph{Test-time search and verification.}
Chain-of-thought and self-consistency establish single-path and sampling
baselines \citep{wei2022cot,wang2023selfconsistency}, Tree of Thoughts, RAP, and
LATS add explicit search \citep{yao2023tot,hao2023rap,zhou2024lats}, and repeated
sampling and adaptive compute study how to spend test-time budgets
\citep{brown2024monkeys,snell2024scaling}.  Process supervision verifies
intermediate steps \citep{lightman2023verify}, Chain-of-Verification checks
generated claims independently \citep{dhuliawala2023verification}, and claim-level
reliability assessment searches for negative evidence on decisive claims
\citep{xu2026clr}.  SWAP verifies steps against an entailment-graph world model
\citep{xiong2025deliberate}, MLR separates plan descriptors from step
execution \citep{xiong2026enhancing}, and DeepControl adapts how much retrieved
information enters search-augmented reasoning \citep{xiong2026adaptive}.  These
methods verify each branch or claim on
its own; \method keeps what verification establishes, failures and successes,
and revises it when the evidence was weak.

\paragraph{Conflict learning and truth maintenance.}
Conflict-driven clause learning keeps learned clauses and propagates them with
two watched literals \citep{marques1999grasp,moskewicz2001chaff}, and parallel
portfolio solvers exchange clauses filtered by quality
\citep{hamadi2009manysat,audemard2009glucose}.  Truth maintenance systems record
the justification of every belief and withdraw beliefs whose support is retracted
\citep{doyle1979tms,dekleer1986atms}.  \method combines the two for language-model
search, where some learned constraints rest on a fallible verifier, so pruning
must be reversible and audited, and where verified claims are worth sharing as
well as refuted ones.

\section{Conclusion}
\label{sec:conclusion}

A shared record of what a search has established should distinguish what was
proved from what a fallible judge believes.  \method freezes rather than deletes
branches pruned by defeasible nogoods, audits a fraction of them, and retracts
nogoods that audits refute; it reuses verified claims as lemmas; and it propagates
nogoods lazily with watched claims.  Each mechanism comes with a guarantee relative
to explicit assumptions, and certified entries can be shared across a portfolio
of generators.  On four tasks, \method improves on permanent nogoods by 0.9 points
with fewer tokens, recovers most of the correct paths that permanent pruning
loses, and gains another 0.9 points with a portfolio.

\section*{Limitations}

Keeping more branches alive widens the search gap, from 0.6 to 1.6 points on our
lattices, so some recovered paths are not found within the budget, and audits
cost tokens that lemmas and lazy propagation must win back.  Retraction depends on audits reaching an accepted answer, so an unsound nogood
that prunes branches whose correct continuations are long may survive the
capped audits.  The final check that triggers retraction can itself err, and a
wrong acceptance retracts a sound nogood.  Lemma reuse assumes local checks and
propagates the errors of stochastic ones, and watched propagation is complete only
as far as retrieval finds the claims a new claim entails.

\bibliography{references}

\newpage
\appendix

\section{Procedures}
\label{app:procedures}

\paragraph{Folio records.}
A nogood record stores its claim identifiers and original spans, its witness and
tier, the checks that confirmed it, the decision levels that introduced its
claims, the branches it has frozen, its audits and their outcomes, and, for each
live branch, its two watched claims.  A lemma record stores the identifiers of
its premises and conclusion, its tier, and the number of reuses.

\paragraph{Watch maintenance.}
When a nogood is learned, its watches on each live branch are two of its claims
that the branch does not entail, chosen with the fewest retrieval neighbors
first, since such claims are least likely to be triggered.  When a retrieved
claim matches a watched claim, the entailment model is asked once; on a positive
answer, the watch moves to another unentailed claim, and if none remains, the
nogood is unit, its last claim is marked forbidden on the branch, and the next
retrieval of that claim triggers the violation check.

\paragraph{Audit policy.}
An audit branch keeps its place in the queue at a fixed fraction of its original
priority and may spend at most a fixed number of tokens before it must reach a
final answer.  A completed audit branch is submitted to the final check like any
other branch; if the check accepts it, the retraction happens before the answer
is returned, and the answer is returned only if it passes the check.

\paragraph{Portfolio sharing.}
Workers write certified nogoods and lemmas to the shared folio immediately.  A
defeasible nogood is shared once it has survived a fixed number of audits in its
own worker and has at most a fixed number of claims.  Each worker keeps its own
watches, and a retraction in any worker is broadcast to all.

\section{Proofs}
\label{app:proofs}

\paragraph{Proposition~\ref{prop:watch}.}
Fix a branch $b$ and a nogood $c$ with claims $S_c$.  \emph{Invariant:} either two
watched claims of $c$ on $b$ are unentailed by $b$, or $c$ is unit with one watched
unentailed claim $q$ and every other claim entailed, or $c$ is violated and $b$ has
been pruned.  When $c$ is learned, the watches are set by checking entailment of
each claim, which establishes the invariant.  Consider a claim asserted on $b$.
If it makes no watched claim entailed, the invariant is preserved, and \method
does nothing.  If it makes a watched claim entailed, retrieval recall ensures the
watched claim is retrieved, and \method checks entailment: in the first case it
moves the watch to another unentailed claim if one exists, which restores the
invariant, and otherwise $c$ becomes unit; in the unit case, entailment of $q$
means every claim of $S_c$ is entailed, so $c$ is violated, which \method detects.
Hence \method prunes $b$ exactly when eager matching of all claims would find $c$
violated.  When a backjump removes claims from $b$, entailed claims may become
unentailed but no unentailed claim becomes entailed, so the watched claims remain
unentailed and the invariant holds without any update.  Entailment is called only
when a retrieved claim is watched, which is the cost claimed.

\section{Worked Example}
\label{app:example}

This appendix follows Figure~\ref{fig:overview}.

\paragraph{Step 1.}
Branch $b_1$ verifies $k_3$ from its premises $k_1$ and $k_2$ with the
language-model verifier, and \method stores the lemma $k_1,k_2\vdash k_3$ with that
tier.

\paragraph{Step 2.}
A conflict on $b_1$ is minimized to $\{k_2,k_5,k_6\}$, and its witness is checked
only by the language-model verifier, so the nogood $c$ is defeasible.  Its watches
are set on every live branch.  Branch $b_4$ already asserts $k_2$, so its watches
are $k_5$ and $k_6$.  Branch $b_4$ also asserts $k_1$, $k_2$, and $k_3$, and the lemma
marks $k_3$ supported without a call.

\paragraph{Step 3.}
Branches $b_2$ and $b_3$, which already entail $k_2$ and $k_6$, assert $k_5$; the
retrieved match triggers the check, $c$ is violated on both, and both are frozen.
The audit draw keeps $b_3$ alive as an audit branch.

\paragraph{Steps 4 and 5.}
Branch $b_4$ asserts $k_6$, so the watch on $k_6$ cannot move, and $c$ is unit on
$b_4$ with the watch on $k_5$.  The audit branch $b_3$ reaches an answer that the
final check accepts, which shows that $c$ is unsound; $c$ is retracted.

\paragraph{Step 6.}
Branch $b_2$, frozen only by $c$, is reinstated with its claims and frontier.
Branch $b_4$ never asserts $k_5$, so no entailment call is ever made for $c$ on
$b_4$; eager matching would have checked $c$ against $b_4$ at every step.

\end{document}